# Fine-Grained Detection of Apparel Components and Accessories for Intelligent Digital Fashion Systems

Ngoc Hong Tran[1], Minh-Khang Luu[1], Ngoc-Son Le[2], and Thuy-Hang T. Le[3*]

## Abstract

This study proposes a deep learning approach for fine-grained apparel and accessory detection to support digital fashion design processes. We investigate and compare two models, YOLOv8 and RT-DETR, to detect multiple categories of clothing parts and wearable items, including shirts, pants, hats, glasses, and shoes, using bounding box localization and class labeling. Moreover, we also applied Feature Pyramid Network (FPN) to improve multi-scale feature representation. We found that RT-DETR consumes 8 times computing time cost by YOLOv8, but provides competitive accuracy with robust contextual modeling. Whereas, YOLOv8 has a stronger real-time detection capability, while RT-DETR. The result findings present that AI-driven apparel detection can serve as an effective foundational layer for the current intelligent digital fashion systems.

## Introduction

Accurate localization and classification of clothing parts and wearable accessories, such as shirts, pants, hats, glasses, and shoes, can facilitate design analysis, style evaluation, digital cataloging, and the development of intelligent fashion systems. However, identifying the components of clothing presents unique challenges, including variations in proportion, concealment, distorted shapes, and complex textures.

In recent years, transformer-based architectures have shown strong potential in visual understanding tasks. Xie et al. (2021) introduces SegFormer which is a hierarchical transformer encoder combined with a lightweight multilayer perceptron decoder to generate high-resolution segmentation maps efficiently. In this work, the transformer architectures can better capture long-range dependencies and contextual relationships between clothing elements and human body parts. Experimental results demonstrate competitive segmentation performance on several benchmarks while maintaining computational efficiency. However, in this work, they did not focus on detecting different apparel and accessories on the human body. Besides, in another work, Sidnev et al. (2020) did not approach the semantic way as in (Xie et al., 2021). The authors have explored clothing detection and landmark localization. The DeepMark framework proposes a one-shot detection architecture based on CenterNet to detect clothing items and estimate landmarks simultaneously.

[1] Computer Science Program, Faculty of Engineering, Vietnamese-German University
[2] Faculty of Information Technology, University of Science, Vietnam National University – Ho Chi Minh City
[3] Architecture Program, Faculty of Engineering, Vietnamese-German University
*Corresponding Author: hang.ltt@vgu.edu.vn

The authors used DeepFashion2 dataset to evaluate the method. The results achieved 0.723 mean Average Precision (mAP) for bounding box detection and 0.532 mAP for landmark detection. Although efficient, the work focused on only clothes, while our approach targeted to detect human apparels as well as accessories.

Under motivation of the above works, in this paper, we implemented and evaluated two AI models which are YOLOv8 and RT-DETR. CNN-based detectors such as the YOLO (You Only Look Once) family (Ultralytics, n.d.) emphasize real-time inference and efficient feature extraction, making them suitable for interactive design applications.

Additionally, the transformer-based detectors (e.g., RT-DETR) use global attention mechanisms to model contextual relationships (Zhao et al., 2023). It results in a strong performance in complex cases. Actually, the fashion elements often have different scales in photos. Thus, the smaller accessories such as glasses or hats can be particularly difficult to detect. Whereas, the feature pyramid networks (FPNs) have proven effective in enhancing multi-scale feature learning by integrating hierarchical information across different layers of a backbone network (Lin et al., 2017). Therefore, integrating FPN mechanisms into modern detection architectures may therefore improve performance for fashion-specific object categories. Moreover, our proposed system performs bounding box localization and class labeling for multiple apparel categories, including clothing parts and wearable accessories.

The remainder of this paper is organized into 5 sections. Section 2 presents the related works with their pros and cons. Methodology of the proposal including data source and selected deep learning models is presented in Section 3. Section 4 demonstrates the experiments involving evaluation metrics and results analysis. Eventually, conclusion and future works are expressed in Section 5.

## Literature Reviews

CNN-based architectures have been widely used for clothing segmentation and parsing tasks. Xiang et al. introduced FashionSegNet (2023) as an encoder–decoder architecture with a ResNet-50 backbone and spatial pyramid pooling to enhance multi-scale feature extraction. Evaluations on the DeepFashion2 dataset reported approximately 74.55% mean Intersection over Union (mIoU) and improved boundary segmentation performance compared with earlier segmentation models such as DeepLabV3+ and PSPNet. Besides, the model has a high computational complexity. It can limit the deployability in real-time applications. However, the other approaches have shown improvements in accuracy and mean Average Precision (mAP) on CC-ReID benchmarks, although their performance strongly depends on the accuracy of clothing segmentation models (Wang et al., 2025).

Li et al. proposed a two-stream multi-task network (2019) in clothing category, attributes, and landmarks. The work demonstrates that multi-task learning can significantly enhance performance by sharing representations across related tasks. Whereas, to address real-time and practical deployment, Chang and Zhang developed a lightweight approach based on the YOLOv5 architecture (2022). The experimental results achieve competitive accuracy with faster inference speed compared to traditional two-stage detectors such as Faster R-CNN. Their work highlights the effectiveness of one-stage detectors for real-world fashion applications. In another direction, Xiang et al. introduced a deep sparse convolutional neural network to improve feature representation (2022). By incorporating sparse structures and advanced architectural designs, their model outperformed conventional CNNs such as VGG and AlexNet in terms of accuracy and generalization.

In this paper, we proposed a deep learning approach using YOLOv8 for the real time objective, and transformer based model that is RT-DETR to improve a better accuracy.

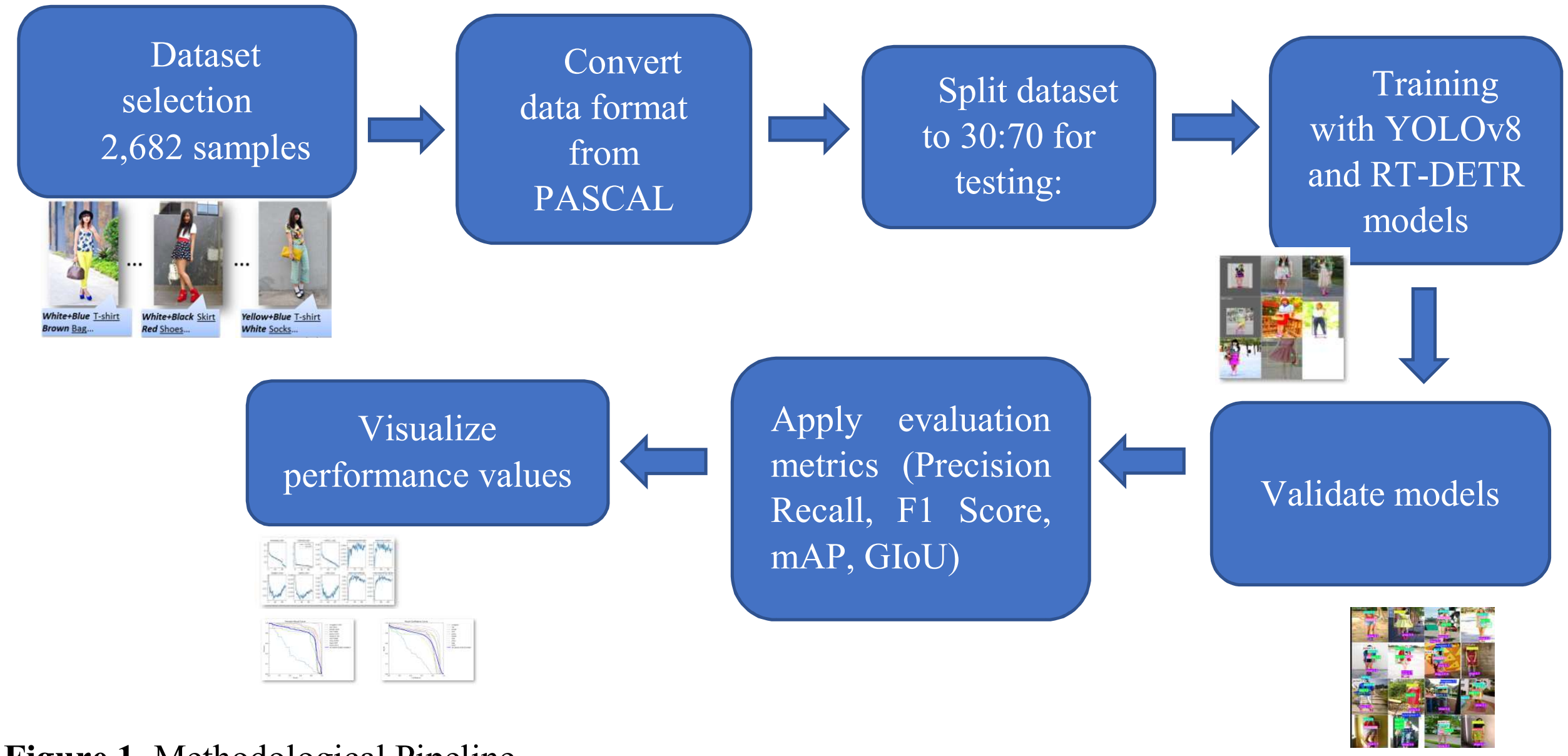

**Figure 1.** Methodological Pipeline

## Research Methodology

The step-by-step work pipeline is presented in Figure1. First, we collect data from (Liu et al., 2014). To facilitate compatibility with modern object detection frameworks, the dataset is subsequently converted into the YOLO format, which is required for training YOLOv8 and RT-DETR models. The processed dataset is then partitioned into training and testing subsets using a 70:30 split ratio. Then, both YOLOv8 and RT-DETR models are trained on the training dataset. After that, model validation is conducted to ensure generalization capability and to prevent overfitting. Finally, evaluation metrics such as Precision Recall, F1 Score, mAP, GIoU are applied to quantitatively assess and compare the performance of the two models. The details are discussed in the following parts.

### *Data source*

The Colorful Fashion Dataset (Liu et al., 2014) consists of 2,682 images. This data remove skin, face, background information. There are 10 classes in the data for sunglass, hat, jacket, shirt, pants, shorts, skirt, dress, bag, shoe. A sample of the dataset is illustrated in Figure 2. The annotations are originally provided in the PASCAL VOC format and stored as XML files (see Figure 3). To ensure compatibility with the selected YOLOv8 and RT-DETR models, the annotations are subsequently converted into the YOLO format, where labels are stored as TXT files (see Figure 4). The dataset is then divided into training and validation subsets with a ratio of 70% and 30%, respectively.

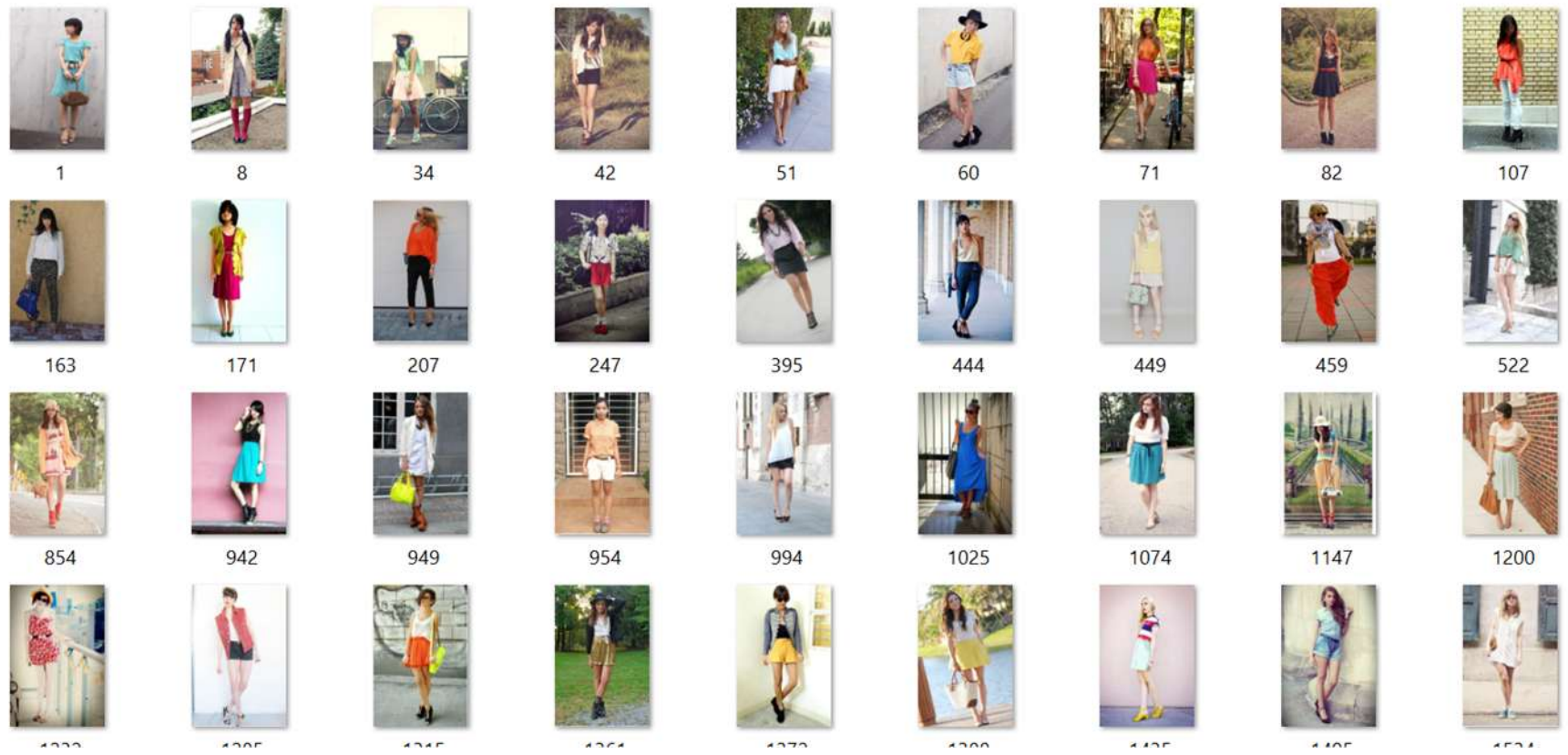

**Figure 2.** A sample of Colorful Fashion Dataset

### *Selective deep learning models*

***YOLOv8.*** is released by Ultralytics in 2023 (Ultralytics, n.d.). It is an advanced version of the YOLO family designed to improve both detection accuracy and computational efficiency (see Figure 5). It introduces redesigned backbone and neck architectures to enhance feature extraction, along with an anchor-free split head for more efficient prediction. Additionally, YOLOv8 provides multiple pre-trained variants to accommodate different performance requirements. During training, it adopts CIoU and DFL loss functions to refine bounding box regression for small object, and uses binary cross-entropy for classification.

```
<object>
    <name>bag</name>
    <pose>Unspecified</pose>
    <truncated>0</truncated>
    <difficult>0</difficult>
    <bndbox>
        <xmin>240</xmin>
        <ymin>231</ymin>
        <xmax>325</xmax>
        <ymax>344</ymax>
    </bndbox>
</object>
```

**Figure 3.** PASCAL VOC Format for Object Annotation. ‘bag’ is one of 10 object annotations.

```
3 0.568750 0.257500 0.327500 0.175000
8 0.706250 0.480833 0.212500 0.188333
9 0.557500 0.867500 0.335000 0.235000
6 0.531250 0.511667 0.422500 0.423333
```

**Figure 4.** YOLO Format for Object Annotation. ‘8’ is the index of ‘bag’ in the list of 10 object annotations.

In digital fashion design, YOLOv8 is effective for recognizing apparel items along with associated accessories in real time. Its fast inference and single-stage detection enable efficient identification of multiple objects. In particular, it is also effective for small objects, so, it is also good to identify fine-grained fashion items such as bags, belts, or hats.

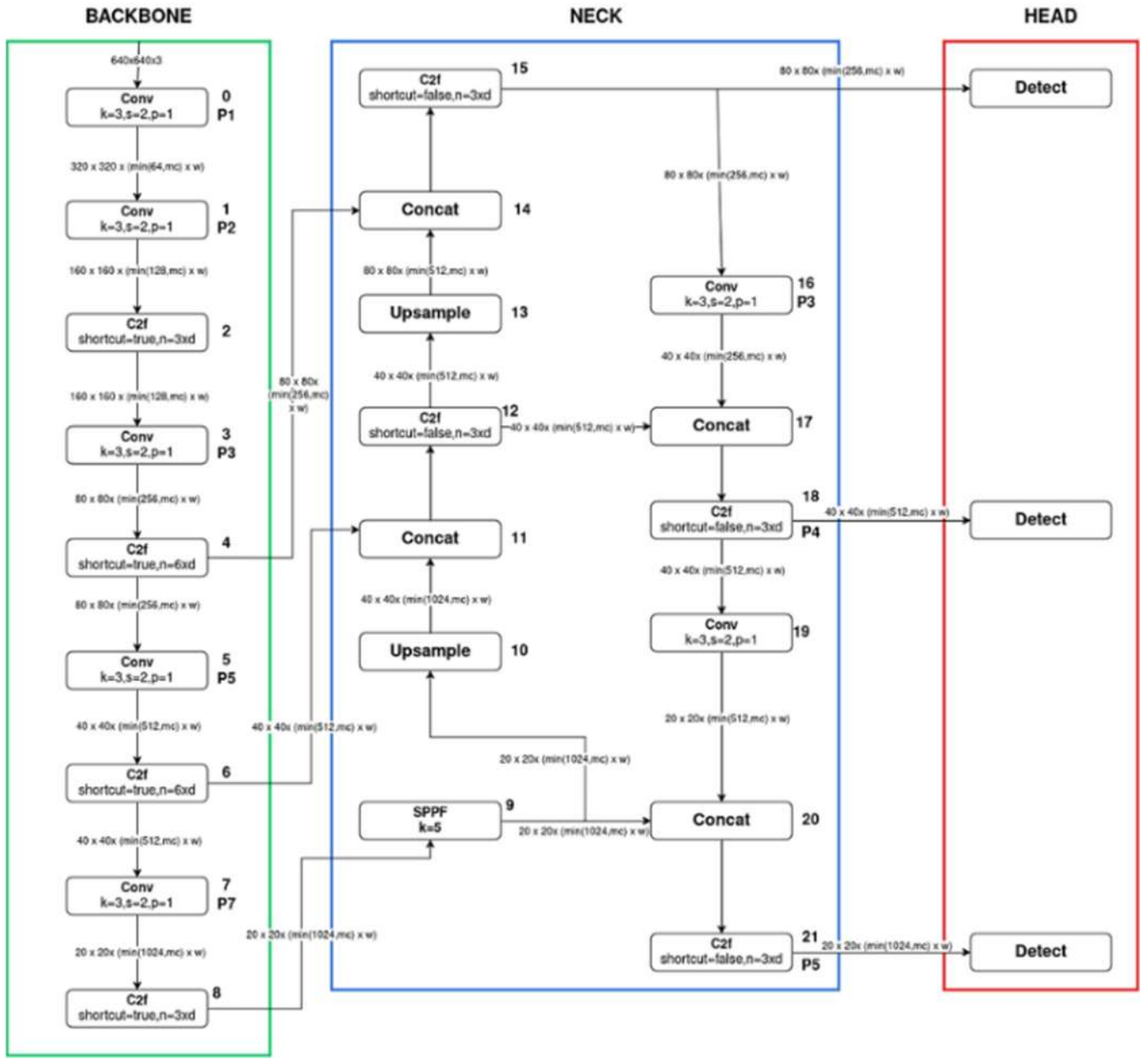

**Figure 5.** YOLOv8 Architecture (Timilsina, 2024)

***Real-Time Detection Transformer (RT-DETR).*** was introduced by Vaswani et al. in 2017. It replaces recurrent networks with self-attention mechanisms (Zhao et al., 2023). RT-DETR enables parallel computation and improved modeling of long-range dependencies. This design has significantly advanced tasks, such as machine translation and text generation, as well as, inspired models like BERT, GPT, and T5 (see Figure 6). In addition, RT-DETR integrates a hybrid encoder and IoU-aware query selection to reduce computational cost while maintaining high accuracy.

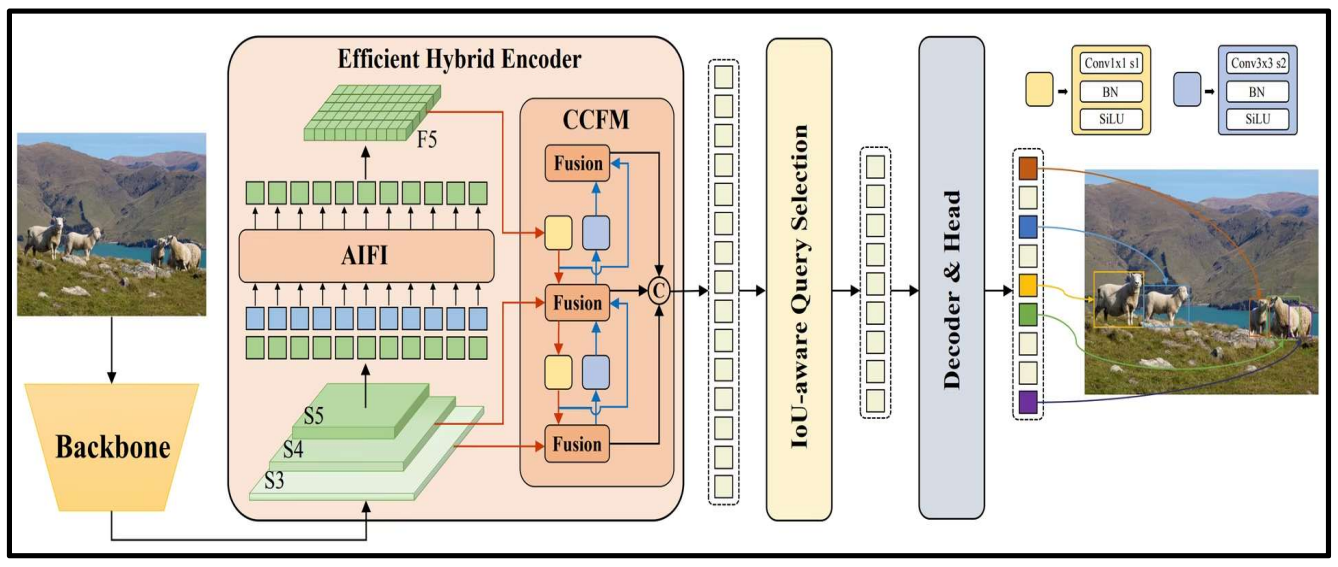

**Figure 6.** Architecture of RT-DETR (Zhao et al., 2023)

For digital fashion applications, RT-DETR captures global context and modeling relationships between apparel and accessories. It also performs well in complex scenes with occlusion or multiple interacting items. Generally, compared to YOLOv8, RT-DETR generally requires higher computational resources.

# Experimentation

***Evaluation Metrics.*** In this section, we leverage different evaluation metrics to investigate the effectiveness and efficiency of the selected deep learning models, such as Precision, Recall, F1 Score, mAP (Elgendy, 2020; Goodfellow et al., 2016; Wu & Xu, 2024), GIoU (Tran et al., 2022).

**Precision**. measures the accuracy of the positive predictions made by a model. It tells us how many of the predicted positive instances are actually correct

$$Precision = \frac{True\ Positives\ (TP)}{True\ Positives\ (TP) + False\ Positives\ (FP)} \quad (1)$$

**Recall**. measures how well the model identifies all relevant instances, i.e., the proportion of actual positive cases that the model correctly identifies.

$$Recall = \frac{True\ Positives\ (TP)}{True\ Positives\ (TP) + False\ Negatives\ (FN)} \quad (2)$$

**F1 Score**. provides a balanced evaluation of model accuracy. It is particularly useful when precision and recall are imbalanced or when the dataset has imbalanced classes.

$$F1\ Score = 2 \times \frac{Precision \times Recall}{Precision + Recall} \quad (3)$$

**Mean Average Precision (mAP)**. is a key performance metric used in object detection tasks to evaluate the accuracy of a model.

$$mAP = \frac{1}{n} \sum_{k=1}^{k=n} AP_k \quad (4)$$

where n is the number of classes, $AP_k$ is the average precision of class k.

In object detection, mAP@50 measures object detection accuracy by a single overlap threshold of 50%, while mAP@50-95 provides a more comprehensive evaluation by averaging performance across multiple thresholds ranging from 50% to 95% overlap.

**Generalized Intersection over Union (GIoU) Loss.** evaluates bounding box regression performance.

$$GIoU = IoU - \frac{|C \backslash (A \cup B)|}{|C|} \quad (5)$$

The loss function is defined as:

$$L_{GIoU} = 1 - GIoU \quad (6)$$

where A and B are predicted and ground-truth bounding boxes, C is the smallest enclosing box covering both A and B..

### *Performance Comparison*

Table 1 presents the comparison between RT-DETR and YOLOv8. We can see that RT-DETR performs better in most evaluation metrics. RT-DETR achieves a higher precision of 0.794, while YOLOv8 achieves 0.764. This result indicates fewer false positives. RT-DETR also obtains a higher recall of 0.777, compared to 0.754 for YOLOv8. Thus, RT-DETR detects more relevant objects.

**Table 1.** Comparison on Performance of RT-DETR and YOLOv8.

| | RT-DETR | YOLOv8 |
|---|---|---|
| Precision | 0.794 | 0.764 |
| Recall | 0.777 | 0.754 |
| mAP50 | 0.779 | 0.781 |
| mAP50-95 | 0.541 | 0.528 |
| Val GIoU Loss | 0.425 | 1.159 |
| F1-Score | 0.7852 | 0.7588 |

In addition, RT-DETR has a higher F1-score of 0.7852, while YOLOv8 reaches 0.7588. This result shows that RT-DETR provides more reliable detection performance. RT-DETR has a higher mAP50–95 score of 0.541, while YOLOv8 has 0.528. This metric evaluates performance across different IoU thresholds. The result makes it more comprehensive. It also indicates that RT-DETR is more stable across different overlap conditions. Moreover, RT-DETR has a lower validation GIoU loss of 0.425, compared to 1.159 for YOLOv8. So, RT-DETR produces more accurate localization.

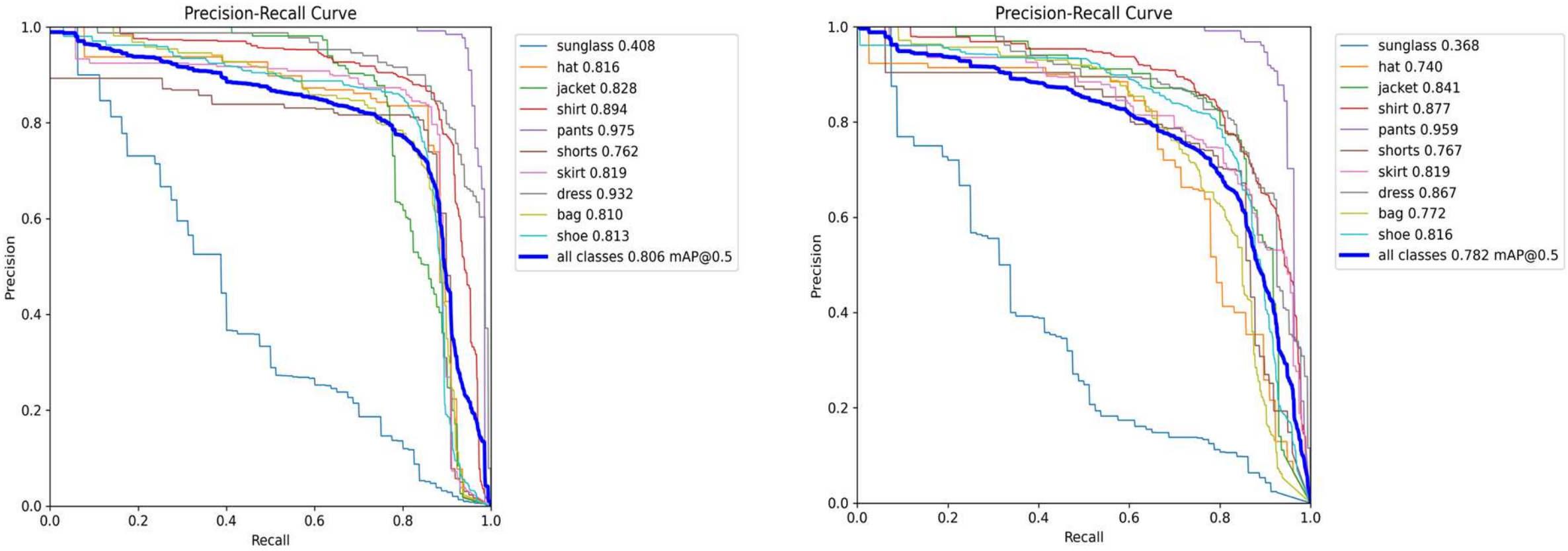

a) RT-DETR

b) YOLOv8

**Figure 7.** Precision Recall

However, YOLOv8 slightly outperforms RT-DETR in mAP50. YOLOv8 achieves 0.781, while RT-DETR achieves 0.779. The difference is very small. It appears only at a single IoU threshold. The mAP50–95 metrics with multiple thresholds are still higher with RT-DETR. Thus, RT-DETR achieves better results in accuracy, robustness, and localization quality. YOLOv8 shows competitive performance, but it does not outperform RT-DETR overall.

Moreover, Figure 7 presents Precision–Recall (PR) curves of RT-DETR (Figure 7-a) and YOLOv8 (see Figure 7-b). Overall, RT-DETR demonstrates slightly superior performance compared to YOLOv8 because RT-DETR has a higher mean Average Precision at IoU 0.5 (mAP@0.5) of 0.806, compared to 0.782 for YOLOv8 with an improvement of +0.024. At the class level, RT-DETR outperforms YOLOv8 in 6 out of 10 classes, including sunglasses (0.408 vs. 0.368)*,* hat (0.816 vs. 0.740)*,* shirt (0.894 vs. 0.877)*,* pants (0.975 vs. 0.959)*,* dress (0.932 vs. 0.867)*, and* bag (0.810 vs. 0.772).

In contrast, YOLOv8 has better results in 3 classes, namely jacket (0.841 vs. 0.828), shorts (0.767 vs. 0.762), and shoes (0.816 vs. 0.813), although both models obtain identical performance for the skirt class (0.819). From the Precision Recall curves, the bold blue curve represents the average performance of RT-DETR generally lies above that of YOLOv8 across most recall values. So, precision–recall trade-offs are better and detection quality is more stable. In particular, RT-DETR maintains a higher precision at medium-to-high recall regions. However, YOLOv8 shows competitive performance in certain categories, such as *jacket* and *shoes*. Hence, YOLOv8 remains effective for specific object characteristics. Furthermore, both models achieve strong detection performance. However, RT-DETR provides more consistent and overall superior results across the majority of classes as in the Precision Recall curve.

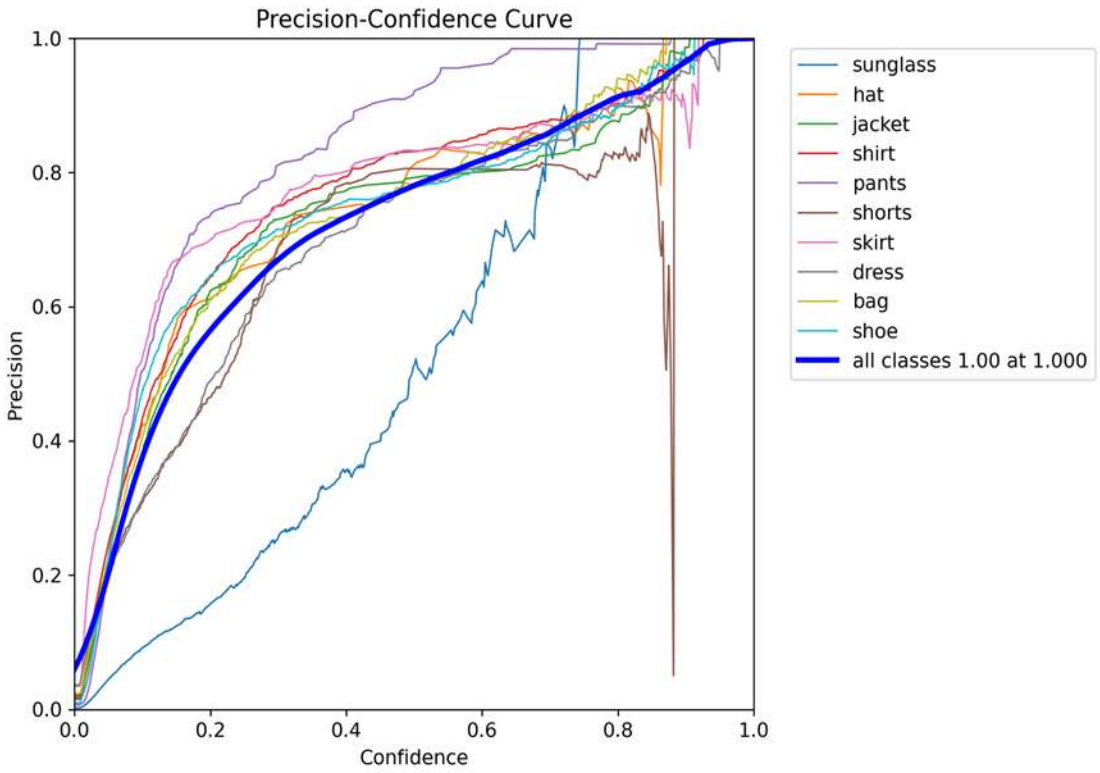

a) RT-DETR

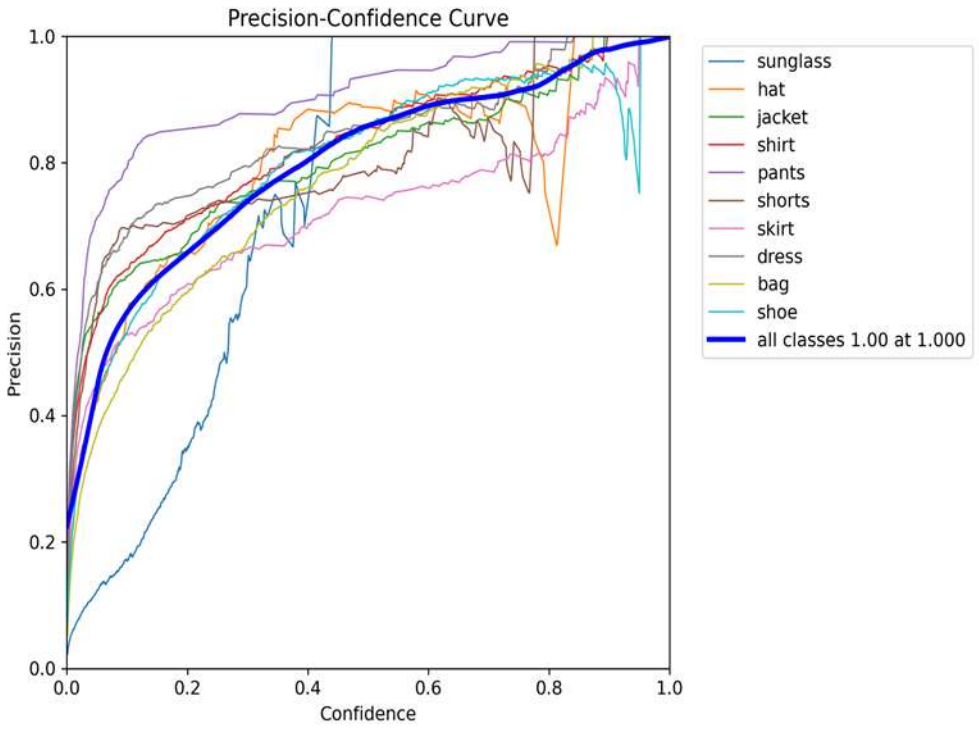

b) YOLOv8

**Figure 8.** Precision Confidence

Figure 8 illustrates the Precision–Confidence curves of RT-DETR (see Figure 8–a) and YOLOv8 (see Figure 8-b). These curves describe how prediction precision evolves as the confidence threshold increases. Overall, both models exhibit the expected trend where precision improves with higher confidence thresholds. However, YOLOv8 demonstrates a slightly stronger performance in the low-to-mid confidence range. Specifically, at a confidence level of approximately 0.25, YOLOv8 achieves a precision of about 0.75. Whereas, RT-DETR reaches around 0.70. Similarly, at a confidence threshold of 0.50, YOLOv8 maintains a higher precision of approximately 0.85, compared to 0.82 for RT-DETR. Thus, RT-DETR shows a smooth and steadily increasing trend.

In contrast, YOLOv8 exhibits a steeper initial rise. YOLOv8 is more confident in filtering out low-quality predictions early and higher precision at lower thresholds. Despite YOLOv8’s advantage in early precision, the smoother progression of RT-DETR may indicate better reliability and less sensitivity to threshold selection. Thus, RT-DETR can provide more predictable performance across a wider range of operating points, whereas YOLOv8 is preferable in applications with a required higher precision at relatively lower confidence thresholds. Therefore, YOLOv8 has higher precision at comparable confidence levels, particularly in the low-to-mid threshold region. And, RT-DETR has more stable and gradual performance.

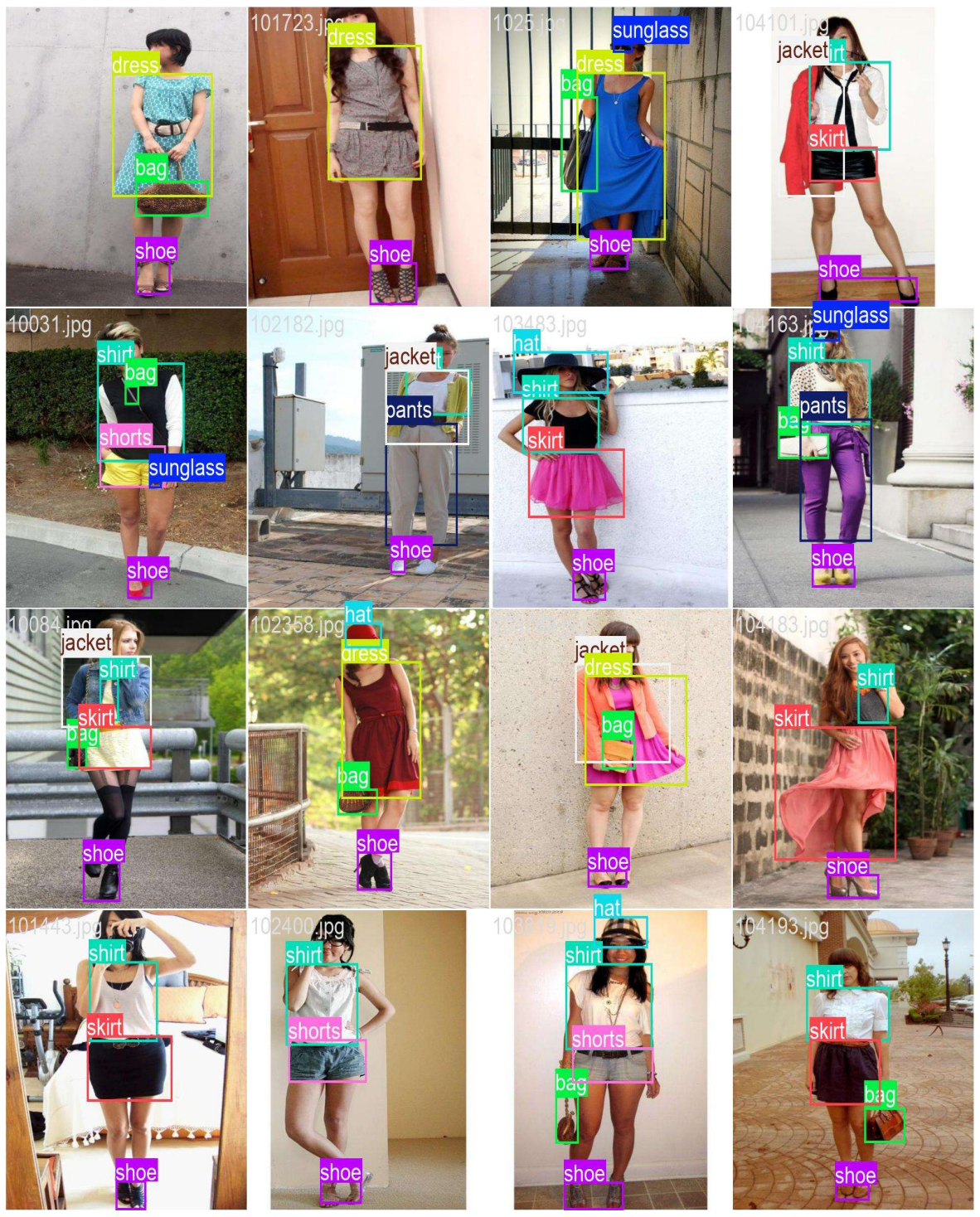

**Figure 9.** A Sample of Apparel and Accessories Detection using RT-DETR

Moreover, Figures 9 and 10 present sample results of detecting apparel and accessories on people using a camera. Figure 9 shows the detection results produced by RT-DETR, while Figure 10 illustrates the results obtained from YOLOv8.

### *Computational Efficiency*

Despite its stronger performance, RT-DETR requires substantially higher computational time. The total processing time for RT-DETR is 8.670.7 seconds, compared to only 1.221.5 seconds for YOLOv8. Therefore, YOLOv8 gets approximately seven times faster (see Figure 11). Eventually, RT-DETR offers better accuracy. YOLOv8 is significantly more efficient and more suits real-time or resource-constrained applications.

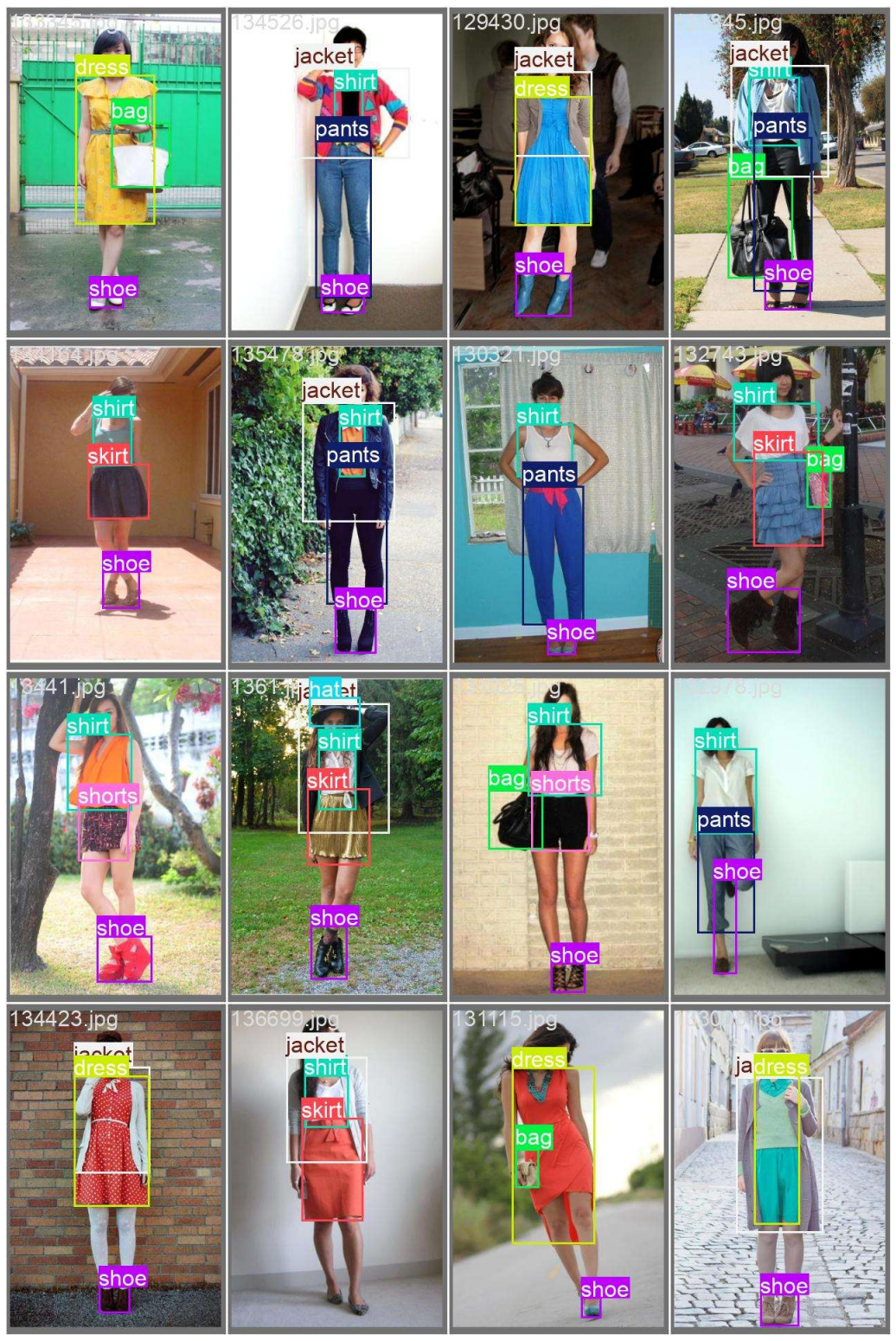

**Figure 10.** A Sample of Apparel and Accessories Detection using YOLOv8

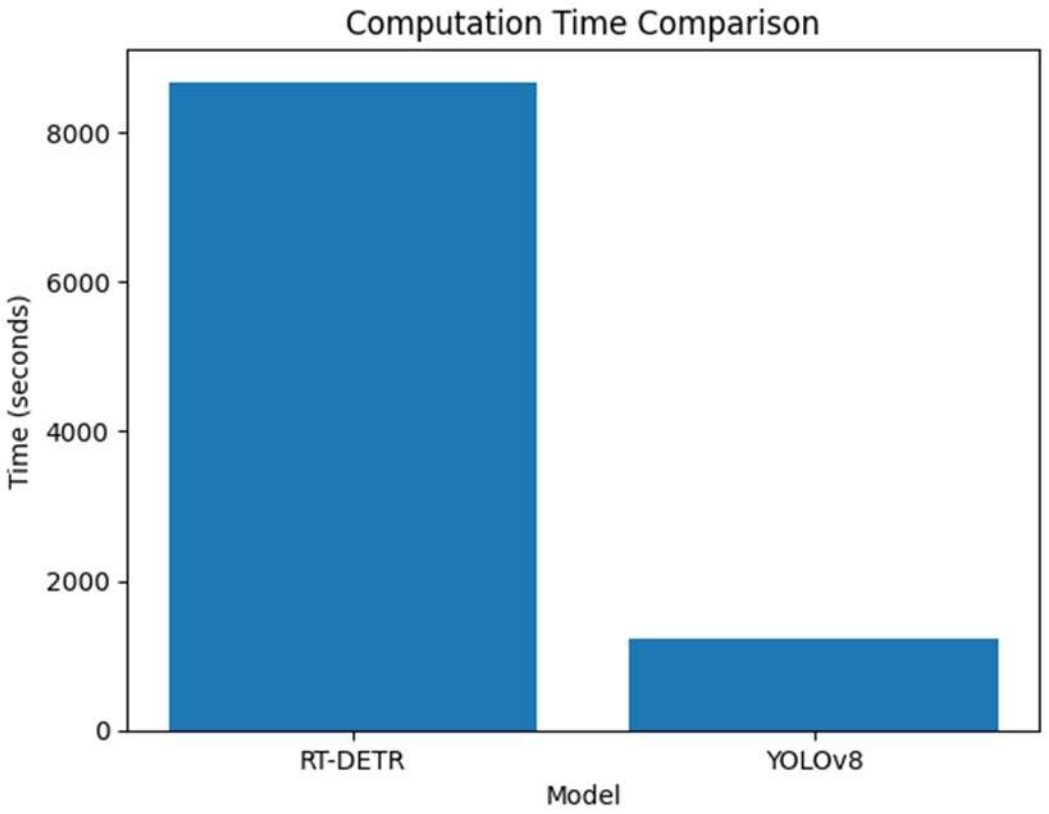

**Figure 11.** Comparison on Computation Time of RT-DETR and YOLOv8

## Discussion and Conclusion

This study presents an object detection approach for identifying apparel parts and accessories from images of people wearing them. The proposed framework focuses on detecting fine-grained clothing components and wearable items under real-world conditions. The experimental results presents that the transformer-based model RT-DETR achieves strong performance across multiple evaluation metrics, while YOLOv8 demonstrates competitive performance and significantly faster processing time. Therefore, YOLOv8 is more suitable for real-time applications or systems with limited computational resources. In fact, the results highlight the effectiveness of transformer-based models for fine-grained apparel detection tasks. At the same time, the choice of model depends on the application requirements, which may prioritize either accuracy or efficiency.

For future work**,** the system can be extended to handle more diverse clothing styles, complex occlusions, and larger datasets. It can also be integrated into real-world applications such as fashion analysis, smart retail, and virtual try-on systems.